\pdfoutput=1
\documentclass[11pt]{article}
\usepackage[final]{acl} %
\usepackage{times,latexsym,tipa}
\usepackage[T1]{fontenc}
\usepackage[utf8]{inputenc}
\usepackage{microtype,inconsolata,graphicx,booktabs,adjustbox,amsmath,enumitem,xcolor}
\usepackage{fvextra,upquote,newunicodechar}
\newunicodechar{→}{\ensuremath{\rightarrow}}
\newunicodechar{ʃ}{\textesh}

\setlist{noitemsep,leftmargin=*,topsep=2pt}

\author{Edoardo Signoroni \\ NLP Centre, Faculty of Informatics \\ Masaryk University \\ Botanická 68a, 602 00 Brno, Czechia \\ \texttt{e.signoroni@mail.muni.cz} \And
 Pavel Rychlý\\ NLP Centre, Faculty of Informatics \\ Masaryk University \\ Botanická 68a, 602 00 Brno, Czechia \\ \texttt{pary@fi.muni.cz}}

\title{PacìMT\thanks{\textit{Pacì Paciana} was a brigand from the Val Brembana, near Bergamo, remembered in popular tradition as a local Robin Hood who stole from the rich to give to the poor. A hero to some and a common brigand to others, he became, together with his friend Giopì, one of the best-loved characters of the Bergamasque puppet theater, still performed today. Our models, too, take from large LLMs and languages to give to small ones.}: Advancing Machine Translation for Underserved Eastern Lombard}
\begin{document}
\maketitle

\begin{abstract}

Eastern Lombard has almost no parallel data and no translation system of its own, and current LLMs do not write it reliably. We build PacìMT, the first Italian$\to$Eastern Lombard machine translation models, from few, readily available data from dictionaries, sayings, a Gospel translation, and 27k untranslated sentences. We compare eight LLMs with seven prompting strategies, and four model types trained on gold data, on our own back-translations, and on translations by the best LLM. Our own back-translation gives most of the gain from authentic text; LLM translations into Lombard add the rest. Two students, ByT5 (60.2 chrF++) and a 23M-parameter character model (58.4), outperform the LLM setup that created their data (57.3), and the character model outperforms a fine-tuned NLLB 27 times its size; the best LLM setup, with examples from the benchmark, reaches 65.0. Two native speakers rank the systems as chrF++ does and cannot distinguish ByT5 from the LLM given benchmark examples. Finally, for the three features we examine, the forms the systems write follow the description given to the LLM, and the students keep them. We release the relevant code, models, and data.

\end{abstract}

  \textnormal{\phantom{.}\hfill\textit{``Perché 'l Ciapì... al va tögh indove n'è e 'l na porta 'ndo n'è mia!''}} \\ %
  {\phantom{.}\hfill\small`Because Ciapì... He takes where there is and brings it where there is not!' (Giopì about Pacì Paciana, Bergamasque puppet theater)}

\section{Introduction}
\label{sec:introduction}

In recent years, machine translation (MT) research has slowly been bringing into focus less-resourced languages and varieties, mostly as part of massively multilingual projects such as NLLB \citep{nllb2022} or FLORES+ \citep{goyal2022flores}. However, language variation is still mostly seen as ``noise'' to be smoothed out \citep{luetgen-etal2026-variety}, with whole language continua bunched into one single ISO label \citep{ramponi-2024-language}. Many language varieties are still underserved by the NLP community, and the web data that exist for them are often mislabeled or unusable \citep{kreutzer-etal-2022-quality}.

This is true also for Lombard, a Gallo-Romance \citep{brasca2026comparing} continuum with around 2.5M speakers across Northern Italy and Switzerland \citep{signoroni-rychly-2026-fiur}. In Italy it has neither official status nor concrete protection, being recognized only at the regional level, as intangible cultural heritage \citep{signoroni-rychly-2026-fiur}, and UNESCO lists it as ``definitely endangered'' \citep{moseley-nicholas2010atlas}. Nowadays it is mostly spoken. Written production is limited and spread across several competing spelling systems \citep{signoroni-rychly-2026-lombardographia}, leading to poor representation in text corpora \citep{signoroni2026chinas} and weak results with language models \citep{signoroni-rychly-2026-llms}. When translating into Lombard, models score close to or below a simple copy of the source, and tend to write Western forms even when asked for Eastern ones, especially when translating from English \citep{signoroni-rychly-2026-fiur}.

In this complex situation, specific Lombard varieties are severely under-represented: despite accounting for an estimated quarter to two fifths of all Lombard speakers, Eastern Lombard varieties (primarily Bergamasque and Brescian) have little data available, let alone NLP tools that support them. In samples from two large web corpora, only 3\% (HPLT 3.0) and 13\% (Glot500) of the Lombard examples are in an Eastern spelling \citep{signoroni2026chinas}.

We collect readily available data, such as dictionaries, collections of sayings, and a Gospel translation (often the only data available for under-resourced language varieties), together with about 27k untranslated sentences, to experiment with Italian$\rightarrow$Eastern Lombard MT. We focus on translation into Lombard because this is where a system has to choose a variety. %

We want to answer four questions:

\begin{itemize}
    \item R1: How far can we go with these data alone?
    \item R2: What can frontier LLMs contribute to MT for under-resourced varieties?
    \item R3: How small can the model be?
    \item R4: Which Lombard do the models write, and what do native speakers think of it?
\end{itemize}

Our contributions build towards answering these questions:

\begin{itemize}
  \item an evaluation of eight LLMs with seven prompting strategies (R2);
  \item PacìMT, Italian$\to$Eastern Lombard models of four types (character, subword, ByT5, NLLB) trained on gold data, on our own synthetic data, and on those of an LLM (R1, R2);\footnote{PacìMT is available at \url{https://huggingface.co/Audhwer} and \url{https://github.com/edoardosignoroni/paci-mt}.}
  \item a 23M-parameter character model that outperforms our fine-tuned NLLB, 27 times larger, and the LLM setup that created its training data (58.4 vs.\ 55.5 and 57.3 chrF++ on \textit{devtest}; R3);
  \item a workflow to distill translations into \emph{a} variety, which others can follow with their own data and description of their variety (R2, R3);
  \item a native-speaker evaluation, compared with automatic metrics and LLM judges (R4);
  \item an analysis of which Eastern Lombard forms the models write, with and without the card (R4).
\end{itemize}

\section{Lombard}
\label{sec:lombard}

Lombard is a Gallo-Romance \citep{brasca2026comparing} continuum of mostly mutually intelligible \citep{coluzzi-etal2018language} local varieties spoken in Lombardy and eastern Piedmont in Italy, and in Ticino and part of Graub\"unden in Switzerland. Recent estimates computed by \citet{signoroni-rychly-2026-fiur} from national statistics \citep{istat_2026} report about 2.5M speakers, very roughly 0.6--1.0M of them of Eastern Lombard. It is ``definitely endangered'' according to UNESCO \citep{moseley-nicholas2010atlas}: children no longer learn it at home as their mother tongue. In Italy, Lombard lives in a state of \textit{dilal\`ia} \citep{berruto1987lingua}: Italian is used for everything formal, and has also entered informal talk and the home, where Lombard used to be the normal choice, becoming the language of primary socialization for most people. Most speakers are bilingual and the two languages often mix, but even mixed usage at home is now trending downwards (in Lombardy, from 26.1\% in 2015 to 18.1\% in 2024; \citealp{signoroni-rychly-2026-fiur}).

The Lombard continuum is mostly divided into two main groups, with the river Adda as the border \citep{bonfadini2010lombardi}. Western Lombard varieties are spoken in Milan, Varese, Como, Lecco, southern Ticino, and eastern Piedmont; Eastern ones in Bergamo, Brescia, and the north of the provinces of Cremona and Mantua. There are also transitional varieties to the north (Alpine) and south. While the West had a model variety, Milanese, the East never had one: Bergamasque and Brescian stand next to each other and differ, with Brescian sharing some features with neighboring Venetian (e.g. feminine plural in \textit{-e}: `the pumpkins' is \textit{i s\"oche} in Bergamasque and \textit{le s\"oche} in Brescian; verb infinitives in \textit{-er}) \citep{bonfadini2010lombardi,signoroni-rychly-2026-fiur}.

Nowadays, Lombard varieties are mostly spoken, and people who write them usually spell by ear. Several spelling systems exist, but none is accepted by all: some are meant for all of Lombard (e.g.\ \textit{Noeuva Ortografia Lombarda}, \textit{Scriver Lombard}), others for just one area or one variety. The Lombard Wikipedia alone uses at least nine. Spelling and variety are thus closely connected in written Lombard \citep{signoroni-rychly-2026-lombardographia}, but most existing datasets and models conflate all Lombard data under one ISO code (\texttt{lmo}) or one NLLB tag (\texttt{lmo\_Latn}).

\section{Related Work}
\label{sec:related}

Parallel data are scarce for most languages \citep[survey:][]{haddow2022survey}, but recent work has tried to compensate for this by leveraging the in-context learning capabilities of LLMs, giving them other material in the prompt, without training.
\citet{zebaze2025incontext} retrieve examples that resemble the input; while hardly better than random ones for large languages, they are clearly useful when translating into small ones.
\citet{frontull2025compensating} split the input into short word sequences and retrieve similar examples for each. With this technique, which we also use, they improve Italian$\to$Ladin (Val Badia) MT on five LLMs. In the opposite direction there is little or no gain, since zero-shot is already good.

\citet{tanzer2024benchmark} put a reference grammar book of Kalamang ($<$200 speakers, almost absent from the web) in the prompt. While this works to a certain degree, the performance still stays below that of a person who learned from the same book. However, \citet{aycock2025can} separate the book's example sentences from its explanations and show that nearly all of the gain comes from the examples. The same happens for Manchu$\to$English: good dictionaries and examples help, but grammar has hardly any impact \citep{pei2025understanding}. \citet{zhang2025read} show that the LLM has trouble finding the right rule in a book; it does better when it is given only the rule it needs, and better still when rules are written as code.
Our grammar card is only one page of focused rules, reducing the need to search for information. It does not teach an unknown language, but tells an LLM that already knows some Lombard which forms and spellings to choose. It contains short example phrases as well as rules, and we did not test the two separately.
In our experiments, too, the examples matter most, but a short description is not useless: on top of fragments, the card still adds minimal gains for seven of eight LLMs (Section~\ref{sec:prompting}).

Synthetic data have long been used effectively in MT, with techniques such as back-translation \citep{sennrich2016improving}, iterative back-translation \citep{hoang2018iterative}, forward translation \citep{zhang2016exploiting}, and sequence-level distillation \citep{kim2016sequence}.
\citet{frontull2024rule} compare three back-translators for Ladin (Val Badia) and Italian (a fine-tuned neural model, a rule-based system, and GPT-3.5), finding that all three help by a similar amount. We want to answer a similar question for Eastern Lombard: our own back-translation already gives most of the gain, and that of a large LLM is only slightly better (Section~\ref{sec:results}).
\citet{degibert2025scaling} let GPT-4o translate English Europarl into seven languages ($\approx$2M sentences each). A 60M-parameter model trained only on this beats zero-shot NLLB-1.3B for four of the seven, but gains flatten after 50--60\% of the data, and GPT-4o itself stays ahead of the models trained on its data, except for Georgian.
In our case, ByT5 and a 23M character model score higher than the LLM setup that made their data, but not than the same LLM with examples from \textit{dev} (Section~\ref{sec:results}).
Grammar can also be used to create the data: \citet{ravikumar2026factorial} and \citet{gonzalezservin2026synthetic} start from a whole grammar book and let an LLM modify or invent example sentences, which are then used to train another model. We use one page on one variety instead, and let the LLM translate existing sentences into it.

The correct handling of language variation and varieties is an open problem in NLP \citep{luetgen-etal2026-variety}. Even ``off-target'' output, i.e.\ text in the wrong language, is still unsolved, above all for low-resource languages and massively multilingual models \citep{sennrich2024mitigating}. A wrong \emph{variety} is harder to notice than a wrong language: for example, LLMs asked for Eastern Lombard tend to write Western forms, at least when translating from English \citep{signoroni-rychly-2026-fiur}.
\citet{ramponi-2024-language} criticizes work that treats the varieties of Italy as uniform languages with a fixed written form and the same needs as Italian or English, and argues for a speaker-centered approach instead.
\citet{vamvas2026translation} show that LLMs understand all six Romansh varieties, but mix them up when writing: only 17\% of the sentences generated in the smallest one are recognized as that variety.
As training data, LLM translations into Romansh hurt the three varieties with the least text, while back-translations of real text help all six. In our setting, with the variety described in the prompt, translations into Eastern Lombard do help on top of back-translation (Section~\ref{sec:results}). %
The description of the variety may avoid the confusion between varieties that made such data harmful there, but we did not test this, and direction is confounded with amount: authentic Eastern Lombard is scarce, Italian text is plentiful.

\section{Data}
\label{sec:data}
\begin{table}[t]
\centering\small
\adjustbox{max width=\linewidth}{\begin{tabular}{lr}
\toprule
\textbf{Data} & \textbf{Sentences} \\
\midrule
\multicolumn{2}{l}{\textit{Gold parallel data (entries or sentences)}} \\
Italian--Eastern Lombard & 77,343 \\
English--Eastern Lombard & 1,071 \\
\midrule
\multicolumn{2}{l}{\textit{Monolingual text}} \\
Eastern Lombard & 26,543 \\
Western Lombard & 98,172 \\
Venetian, Ligurian, Ladin, Friulian & 196,344 \\
\midrule
\multicolumn{2}{l}{\textit{Synthetic data for distillation}} \\
Kimi, Eastern Lombard$\to$Italian & 25,209 \\
Kimi, Italian$\to$Eastern Lombard & 199,888 \\
Our ByT5, Eastern Lombard$\to$Italian & 17,526 \\
Our ByT5, Italian$\to$Eastern Lombard & 199,595 \\
\bottomrule
\end{tabular}}
\caption{Data used for training (entries or sentences). The synthetic rows give the largest setting, after filtering.}
\label{tab:data}
\end{table}

To train and fine-tune our models, we start from monolingual and parallel data (Table~\ref{tab:data}).

For the gold parallel data, we use sources that most under-resourced or endangered languages could have, such as reference dictionaries, a Gospel translation, or some proverbs and sayings. For Bergamasque, we include lexical pairs parsed from a dictionary \citep{berguc,ducato_vocabolario} (62k lines), sayings from a partial Wikisource transcription of a 19th-century book \citep{tiraboschi_proverbi} (711 lines), and the text of a translation of the Gospel of Matthew from the same era \citep{locatelli1860vangelo} (1k lines). The Gospel is also the only gold data parallel with English.
For Brescian, we use word pairs from a dictionary \citep{scaramella2021vocabolario} (13k lines) and a selection of sayings from the web (442 lines). Overall, 89\% of the Italian--Lombard pairs are only one or two words long.

We leverage available monolingual text: orthography-tagged entries from the Lombard Wikipedia \citep{signoroni-rychly-2026-lombardographia}, web corpora labeled as Lombard \citep{hplt3,imanigooghari-etal-2023-glot500,nguyen-etal-2024-culturax}, and text in neighboring languages (Venetian, Ligurian, Ladin, Friulian). During pre-processing we found that the silver (i.e.\ automatically tagged) part of the corpus had some contamination. Using an ad-hoc character 1--4-gram classifier (Appendix~\ref{app:cleaning}), we estimated that the largest ``Western'' silver file contained $\approx65\%$ Romansh text. We manually checked a random subsample of 50 of these lines: 46 were confirmed as Romansh, and 4, mostly very short, were left as uncertain. We removed the lines classified as another language from both the Western and the Eastern side. Both were also checked for repetitive bot-generated content: we allowed 3 sentences per pattern, after masking names and numbers. After cleaning we use 125k Lombard examples (98k Western, 27k Eastern) and 196k from the neighboring languages (84k Venetian, 52k Ligurian, 34k Ladin, 26k Friulian). The Western and neighboring-language text is only used for pretraining. To keep the larger corpora from swamping the target variety, we downsample them and repeat each Eastern sentence 8 times (2k are held out), so that the pretraining mix is 40\% Eastern Lombard, 20\% Western Lombard, and 40\% neighboring languages.%
\footnote{After pretraining, we also found 1.3k Emilian sentences in the Eastern side (47 of 50 confirmed by hand), and discarded them for the successive steps, except where noted. Removing a further 1.5k back-translated pairs that the classifier labeled as not Lombard and retraining the 23M character model left the Italian$\rightarrow$Lombard score practically unchanged (58.1 vs.\ 58.4 chrF++, $p=0.08$).}

As benchmark evaluation data we use a recently released Eastern Lombard FLORES+ translation \citep{signoroni-rychly-2026-fiur,goyal2022flores,maillard2024findings}, made from Italian. We use the \textit{dev} side (997 sentences) to choose models and prompts, to source examples in the prompt benchmark, and to create the grammar card. We then test the models on \textit{devtest} (1,012 sentences). We check that no Eastern Lombard training sentence shares 8 consecutive words with either evaluation split.

\section{Prompting}
\label{sec:prompting}
\begin{table}[t]
\centering\small
\adjustbox{max width=\linewidth}{\begin{tabular}{llccc}
\toprule
\textbf{Model} & \textbf{Best strategy} & \textbf{chrF++} & \textbf{BLEU} & \textbf{COMET} \\
\midrule
Kimi K3.1 Pro & card + fragments & 65.0 & 39.6 & 0.694 \\
Gemma 4 31B & card + fragments & 58.8 & 31.7 & 0.681 \\
Mistral Medium 3.5 & card + fragments & 57.9 & 31.0 & 0.676 \\
Qwen3.5 27B & card + fragments & 57.6 & 30.5 & 0.678 \\
EuroLLM 22B & card + fragments & 41.2 & 14.1 & 0.617 \\
LLaMAntino-3 8B & card + fragments & 40.6 & 13.6 & 0.597 \\
Qwen3.5 2B & card + fragments & 36.5 & 10.0 & 0.587 \\
TowerInstruct 7B & card + sentences & 29.4 & 5.2 & 0.513 \\
\midrule
NLLB 600M (\texttt{lmo\_Latn}) & zero-shot & 30.5 & 7.1 & 0.521 \\
\bottomrule
\end{tabular}}
\caption{Best prompting strategy per LLM, Italian$\to$Eastern Lombard on \textit{devtest}, with examples retrieved from \textit{dev}. NLLB is used with its Lombard tag. All strategies are in Table~\ref{tab:prompting_full}.}
\label{tab:prompting_best}
\end{table}

Our first experiment covers prompting LLMs for translation. As our baseline we keep NLLB-200-600M \citep{nllb2022}, which already supports Lombard as \texttt{lmo\_Latn}. We then test eight LLMs of different size and architecture: Kimi K3.1 Pro \citep{moonshot2026kimi}, Mistral Medium 3.5 \citep{mistral2026medium}, Gemma 4 31B \citep{gemmateam2026gemma4}, Qwen3.5 27B and 2B \citep{qwen3.5}, EuroLLM 22B \citep{eurollm22b2026}, LLaMAntino-3 8B \citep{polignano2024anita}, and TowerInstruct 7B \citep{tower2024alves}. We use temperature 0 and turn off the reasoning mode of Kimi and Qwen. 
Frontier models are prompted through the e-INFRA CZ\footnote{\url{https://www.e-infra.cz/}} infrastructure.

As prompting strategies we start from a zero-shot baseline and then test other approaches: few-shot with similar sentences (3 examples retrieved with BM25; \citealp{robertson2009bm25}); fragment-shot \citep{frontull2025compensating}, i.e.\ examples that share short word sequences with the input; and a one-page grammar card (covering articles, clitics, negation, verbs, spelling). The examples come from the FLORES+ \textit{dev} data; the card was drafted from the same data and then revised by a native speaker. We also test strategy combinations (Table~\ref{tab:prompting_full}; prompts in Appendix~\ref{app:prompts}). We measure chrF++ \citep{popovic2017chrf++} as our primary metric, since character-based metrics are recommended for languages that pretrained metrics do not support \citep{kocmi-etal-2021-ship}, but we also report BLEU \citep{papineni2002bleu} and COMET \citep{rei2022comet22} scores.

As a reference point (Table~\ref{tab:prompting_best}), on \textit{devtest} copied Italian gets 28.7 chrF++ and NLLB 30.5, while zero-shot Kimi achieves 47.0. \texttt{card+fragments} is the best strategy for 7 out of 8 models: Kimi gets 65.0, while the next three models (Gemma, Mistral, and Qwen 27B) are between 57.6 and 58.8; the rest stay below 42 points. The card alone gives +9.4--12.4 over zero-shot for these four strongest models. Fragments alone are better than the card alone, by 5.7--9.8 points, and adding the card to the fragments improves the score by a further 1.3--2.8 (both for all models except TowerInstruct).

To create synthetic training data (Section~\ref{sec:training}), we source the fragments from the gold parallel data instead of the FLORES+ \textit{dev} split, so that no benchmark sentence is used as an example. This is detrimental, likely due to the prevalence of one- or two-word dictionary entries. On \textit{dev}, Kimi gets 48.2 zero-shot, 45.1 with gold fragments, and 60.8 with \texttt{card+gold fragments}. On \textit{devtest}, this last setup reaches 57.3, against 65.0 with fragments from \textit{dev} and 56.4 with the card alone.

\section{Training}
\label{sec:training}

The prompting experiments are instrumental to the core contribution of this work: smaller models that can rival and even surpass, on this translation task, the huge teacher model that created their training data. We fine-tune NLLB-200-600M (615M parameters; \citealp{nllb2022}) and ByT5-base (582M; \citealp{xue2022byt5}) with LoRA \citep{hu2022lora}, and train from scratch character (45M, plus a smaller 23M version) and subword (51M; 12k SentencePiece vocabulary, \citealp{kudo2018sentencepiece}) Transformers \citep{vaswani2017attention}. Settings are in Appendix~\ref{app:hparams}.

We first pre-train the models on denoising corrupted sentences \citep{lewis2020bart} with the pretraining data mixture (40\% Eastern ($\times$8), 20\% Western, 40\% neighboring languages). We then fine-tune them on the gold parallel data.

Next, we attempt iterative back-translation \citep{sennrich2016improving,hoang2018iterative} of the Eastern Lombard sentences, in two rounds, with ByT5 and NLLB, the only two models that learn to translate from the gold data (Section~\ref{sec:results}).
We filter the back-translated Italian for copies, repetitions, odd length, and missing common Italian words, and keep the 80\% with the highest model confidence (17.5k pairs for ByT5, 19.6k for NLLB in the first round). %
We contrast the first round with the same step trained on Kimi's back-translations of the same sentences. Here we prompt Kimi zero-shot, since fragments did not help from Lombard into Italian (86.5 chrF++ zero-shot, 86.3 with fragments, on \textit{dev}).

The next phase involves distilling Kimi \citep{kim2016sequence}. We prompt it to translate 200k Italian Wikipedia sentences into Eastern Lombard with \texttt{card+gold fragments} (57.3 chrF++ on \textit{devtest}, Section~\ref{sec:prompting}). We train all four models with 0, 25k, 50k, 100k, and 200k of these sentences. We add the gold data and Kimi's back-translations of 25k Eastern sentences, and generate the English side of the synthetic pairs from the Italian with Opus-MT \citep{tiedemann-thottingal-2020-opus}.

This step does not continue from the back-translation models: ByT5, NLLB, and the subword model start from our pretraining, and the character models from random weights, like the size search that chose the 23M configuration. Starting the character models from our pretraining instead, or continuing ByT5 and NLLB from their back-translation models, changes the score by less than 0.7 chrF++ (Table~\ref{tab:start_point} in the Appendix).
We use the 45M character model in all steps; the 23M version is a later refinement, whose configuration was chosen with a hyperparameter search \citep{akiba2019optuna} on \textit{dev} chrF++.

We also contrast the impact of distilling a frontier teacher like Kimi against our own ByT5 from the first back-translation round. Both teachers are compared on the same 45M character Transformer and the same Wikipedia sentences; the student of our ByT5 uses no LLM-generated data.

We refer to a model by its name and its last step, which implies the earlier ones: -G after the gold data (-G$^{\circ}$ without our pretraining), -BT after our own back-translation, -BTk with Kimi's back-translation instead, -D after distillation from Kimi with 200k translations, and -D\textsubscript{own} with our ByT5 as teacher; +pt marks a character model started from our pretraining. For example, Char23-D is the 23M character model distilled from Kimi.

We keep the checkpoint with the best \textit{dev} chrF++ and evaluate it on FLORES+ \textit{devtest} with chrF++, BLEU (both with sacreBLEU; \citealp{post2018call}), and COMET.

\section{Results}
\label{sec:results}
\begin{table*}[t]
\centering\small
\adjustbox{max width=\linewidth}{\begin{tabular}{lcccc}
\toprule
\textbf{Training data} & \textbf{Character} & \textbf{Subword} & \textbf{ByT5} & \textbf{NLLB} \\
\midrule
Gold data, without our pretraining & 12.0 / 0.1 / 0.377 & 12.3 / 0.2 / -- & 32.1 / 5.6 / 0.534 & 34.3 / 8.3 / 0.562 \\
Gold data & 12.7 / 0.1 / 0.382 & 14.8 / 0.3 / -- & 31.6 / 5.2 / 0.534 & 38.3 / 10.5 / 0.585 \\
\quad + own back-translation & -- & -- & 52.3 / 21.9 / 0.644 & 47.2 / 17.4 / 0.637 \\
\quad + Kimi back-translation & 46.1 / 16.4 / 0.598$^a$ & 46.2 / 17.2 / 0.604$^a$ & 53.8 / 24.0 / 0.645 & 47.8 / 17.9 / 0.638 \\
\midrule
Distilled from our ByT5 & 52.0 / 21.8 / 0.647 & -- & -- & -- \\
Distilled from Kimi & 58.6 / 26.2 / 0.667$^b$ & 56.9 / 27.5 / 0.666 & 60.2 / 31.9 / 0.678 & 55.5 / 26.5 / 0.669 \\
\quad smaller character model (23M) & 58.4 / 29.5 / 0.668 & -- & -- & -- \\
\midrule
Kimi, as used to create our data & \multicolumn{4}{c}{57.3 / 28.7 / 0.663} \\
Kimi, with examples from FLORES+ dev & \multicolumn{4}{c}{65.0 / 39.6 / 0.694} \\
Italian source copied unchanged & \multicolumn{4}{c}{28.7 / 5.1 / 0.516} \\
\bottomrule
\end{tabular}}
\caption{Italian$\to$Eastern Lombard results on FLORES+ \textit{devtest} (chrF++ / BLEU / COMET). The rows follow the training steps of Section~\ref{sec:training} (-G$^{\circ}$, -G, -BT, -BTk, -D\textsubscript{own}, -D); the character column is the 45M model, except in the 23M row (Char23-D). $^a$Only the sentences that both ByT5 and NLLB could back-translate; Emilian sentences kept. $^b$19 outputs end in long runs of dots; without them, BLEU is 30.1.}
\label{tab:main}
\end{table*}
Below we give the results of our experiments (Table~\ref{tab:main}). All numbers are chrF++ on \textit{devtest}, Italian$\to$Eastern Lombard, unless marked. Statistical tests on automatic metrics are paired approximate randomization with 10,000 samples.

\textbf{R1: gold data alone.}
Using only our \textbf{gold data} has limited impact on the baselines: ByT5 (31.6) is about the same as simply copying the Italian (28.7), and NLLB (38.3) is the only clear gain. The models trained from random weights (character 12.7, subword 14.8) write fluent-looking Lombard that ignores the source: for these models, a dictionary of mostly one- or two-word entries is not enough to learn translation from scratch.
Our pretraining (Eastern and Western Lombard, Venetian, Ligurian, Ladin, Friulian) helps NLLB (+4.0: 34.3$\to$38.3), but not ByT5 ($-$0.5: 32.1$\to$31.6).
Using the gold-data models to generate our \textbf{own back-translation} of the 27k Eastern sentences gives the largest gain for these two models: ByT5 +20.7 (31.6$\to$52.3), NLLB +8.9 (38.3$\to$47.2). A second round, with the improved model as translator, adds only about +1 (ByT5 51.8$\to$52.8, NLLB 46.8$\to$47.7; these runs still include the Emilian sentences, Table~\ref{tab:emilian}).

\textbf{R2: with LLMs.}
Using \textbf{Kimi's back-translation} of the same Eastern Lombard sentences results in only small gains: ByT5 +1.5 (52.3$\to$53.8) and NLLB +0.6 (47.2$\to$47.8) chrF++ (both $p<0.001$). Most of the back-translation gain does not need an external LLM.

\begin{figure}[t]
  \includegraphics[width=\linewidth]{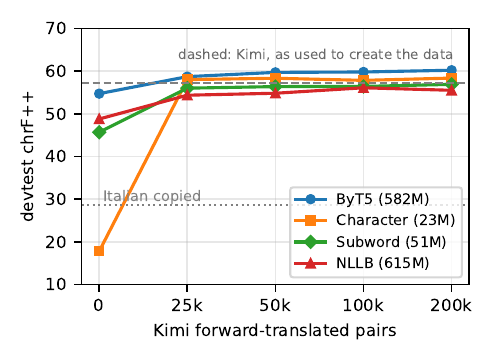}
  \caption{Italian$\to$Eastern Lombard chrF++ on \textit{devtest} by the number of Kimi translations into Lombard added to the gold data and Kimi's back-translations.}
  \label{fig:scaling}
\end{figure}

\textbf{Adding Kimi's translations into Lombard} (Figure~\ref{fig:scaling}, Table~\ref{tab:scaling}) of 0 / 25k / 50k / 100k / 200k sentences improves the students' performance already with the first 25k sentences, after which the scores taper off or flatten (ByT5 54.7 / 58.7 / 59.7 / 59.8 / 60.2; NLLB 48.8 / 54.4 / 54.8 / 56.1 / 55.5; subword 45.7 / 56.0 / 56.4 / 56.4 / 56.9). The character model does not work without Kimi's translations into Lombard (character 23M 17.8 / 58.0 / 58.3 / 57.9 / 58.4).

Two of the \textbf{students beat the Kimi setup that made their data} (card + gold fragments, 57.3): ByT5-D 60.2 (+2.9) and Char23-D 58.4 (+1.1) are better ($p<0.001$). By sentence-level chrF++, the character model beats the teacher on 54\% of sentences, ByT5 on 64\%. However, with examples from \textit{dev}, Kimi gets 65.0, above all our models: the students beat the setup they learned from, not the best use of the frontier LLM.
In the teacher--student setup, Kimi only sees the card and a few gold fragments per sentence, while the students also see all gold data and 25k authentic Lombard sentences. When the teacher has already seen the same data (our own ByT5), its student Char45-D\textsubscript{own} gains only +0.2 over it ($p=0.04$), while the same model taught by Kimi, Char45-D, gains +1.3 ($p<0.001$).
This is consistent with the students profiting from data the teacher never saw, although the two teachers also differ in quality.

Without any LLM, Char45-D\textsubscript{own}, trained on our own ByT5's translations of the same Wikipedia sentences, gets 52.0 with 200k, about the same as its teacher (our ByT5 with back-translation, 51.8, trained before we removed the Emilian sentences). Char45-D, with Kimi's data, achieves 58.6, +6.6 ($p<0.001$). These models, however, are not fully matched: each student also gets its teacher's back-translations, and Kimi's set is larger (25,209 vs.\ 17,526 pairs), because we kept only the 80\% of our own back-translations with the highest model confidence (Section~\ref{sec:training}), while Kimi's were only checked for validity.

\textbf{R3: going smaller.}
Char23-D keeps most of the performance at a fraction of the footprint (Table~\ref{tab:footprint} in the Appendix): it is 1.8 chrF++ below ByT5-D ($p<0.001$), but 25 times smaller on disk (91\,MB vs.\ 2.3\,GB) and more than four times faster on our CPU (0.50 vs.\ 0.11 sentences per second). It also beats NLLB-D, which is 27 times larger, by 2.9 chrF++ ($p<0.001$).

\textbf{Other directions} (Table~\ref{tab:directions}).
Translating Lombard$\to$Italian gives much higher scores (ByT5 75.6, NLLB 72.9, character 23M 70.7), but they could be inflated by the fact that the test set was translated from Italian. English$\to$Lombard is still hard and stays in the low-quality range (models distilled from Kimi 32.6--37.7). This is probably because the English side of our training data is only a single translation of a Gospel and machine translations of the Italian side with Opus-MT \citep{tiedemann-thottingal-2020-opus}.

\section{Native Speakers}
\label{sec:native}
\begin{table*}[t]
\centering\small
\adjustbox{max width=\textwidth}{\begin{tabular}{lcccccccc}
\toprule
\textbf{Translation by} & \textbf{ESA (95\% CI)} & \textbf{Ann.~1} & \textbf{Ann.~2} & \textbf{Major errors} & \textbf{chrF++} & \textbf{COMET} & \textbf{Kimi judge} & \textbf{Gemma judge} \\
\midrule
Kimi (examples from dev) & 65.6 (62.0--68.9) & 62.7 & 68.4 & 0.93 & 65.6 & 0.693 & 88.4 & 78.7 \\
ByT5-D & 63.3 (59.7--66.8) & 61.3 & 65.2 & 0.95 & 60.7 & 0.673 & 87.8 & 76.5 \\
Char23-D & 60.0 (56.5--63.8) & 55.8 & 64.2 & 1.21 & 60.0 & 0.668 & 85.5 & 73.0 \\
NLLB-D & 48.3 (44.7--52.2) & 45.1 & 51.6 & 1.83 & 56.8 & 0.665 & 83.4 & 74.5 \\
Char45-D\textsubscript{own} & 45.5 (41.7--49.3) & 41.0 & 49.9 & 2.06 & 53.3 & 0.649 & 85.1 & 77.6 \\
Human reference & 78.9 (75.9--81.7) & 76.5 & 81.3 & 0.45 & -- & -- & 85.2 & 76.7 \\
Italian copied & 1.4 (0.5--2.6) & 1.3 & 1.6 & 5.05 & 28.8 & 0.517 & 0.3 & 0.7 \\
\bottomrule
\end{tabular}}

\caption{Native-speaker evaluation of 100 \textit{devtest} sentences (Error Span Annotation, 0--100): mean of both annotators with 95\% interval over sentences, mean of each annotator, and major error spans per sentence; mean sentence-level chrF++ and COMET on the same sentences; mean scores of two LLM judges given the same items and instructions (Gemma could not score one copied item).}
\label{tab:esa}
\end{table*}
We asked two native speakers to rate a sample of translations following the Error Span Annotation framework \citep{kocmi-etal-2024-error}: we show them the source sentence and one translation, in which they mark minor and major error spans and omissions, and which they score with a slider from 0 to 100 (no number is shown, so that the score is not anchored to numbers).
Consistent spelling variants do not count as errors, while Italian words and Western Lombard or other dialect forms do, where an Eastern form exists.
The annotators see neither the reference translation nor which system produced each translation. They annotate 100 random \textit{devtest} sentences, each with seven translations (698 items, after merging two identical outputs); each annotator sees the sentences, and the translations of each sentence, in a different random order. We include Kimi's best output (with examples from \textit{dev}), ByT5-D, NLLB-D, Char23-D, and Char45-D\textsubscript{own}. We also include the human reference and the copied Italian as controls. Both annotators took part as unpaid volunteers. Annotator instructions are in Appendix~\ref{app:annotation}.

Both annotators rank the systems in the same order (Table~\ref{tab:esa}), and their scores agree well (Pearson 0.70, Krippendorff's $\alpha$ 0.69). Averaged over both: reference 78.9 $>$ Kimi 65.6 $\approx$ ByT5-D 63.3 ($p=0.52$) $>$ Char23-D 60.0 (Kimi vs.\ Char23-D $p=0.011$, Holm 0.045; ByT5-D vs.\ Char23-D $p=0.064$) $>$ NLLB-D 48.3 $\approx$ Char45-D\textsubscript{own} 45.5 ($p=0.30$) $>$ copy 1.4 (paired Wilcoxon signed-rank tests on per-sentence means, Holm-corrected over all 21 pairs where stated).
Every system is rated below the reference ($p<0.001$). Human evaluation does not distinguish between ByT5-D and Kimi, although the latter is 4.9 points ahead in mean sentence-level chrF++ on these sentences (65.6 vs.\ 60.7).
At sentence level, the annotators' ratings agree only weakly with the automatic metrics (Kendall's $\tau$ over 500 MT items: chrF++ 0.27, COMET 0.21, Kimi judge 0.21, Gemma judge 0.22).

We also carry out a brief LLM-as-a-judge experiment with the same items and instructions, prompting Kimi and Gemma 4 (Appendix~\ref{app:judge}). Both judges rate Kimi's output above the human reference (88.4 vs.\ 85.2; 78.7 vs.\ 76.7), while the annotators put the reference 13 points above Kimi. Here, Kimi is judging its own output. Gemma rates Char45-D\textsubscript{own} (77.6) above Char23-D (73.0) and NLLB-D (74.5), while the annotators give it the lowest MT score (45.5).
Of the ten pairs of MT systems, the Kimi judge orders all but one as the annotators do (NLLB-D and Char45-D\textsubscript{own} are swapped; Kendall's $\tau$ 0.8), while Gemma reverses four ($\tau$ 0.2).

Finally, COMET gives copied Italian 0.517, not far below our systems (0.649--0.693), while the annotators give it 1.4 out of 100: a learned metric that was not trained on Lombard separates wrong-language output poorly.

\section{Which Lombard? Effect of the card}
\label{sec:which}
\begin{table}[t]
\centering\small
\adjustbox{max width=\linewidth}{\begin{tabular}{lrrr}
\toprule
\textbf{Output} & \textit{gh'a} & \textit{m\`ia} & \textit{-si\`u} \\
\midrule
reference & 98\% (355) & 96\% (182) & 96\% (467) \\
Kimi, no help & 0\% (203) & 43\% (191) & 77\% (444) \\
Kimi, card & 94\% (270) & 98\% (201) & 96\% (458) \\
Kimi, fragments & 92\% (300) & 95\% (183) & 95\% (454) \\
Kimi, card+fragments & 97\% (276) & 99\% (182) & 97\% (460) \\
Kimi, teacher setting & 89\% (287) & 98\% (201) & 96\% (455) \\
ByT5-D & 89\% (275) & 98\% (198) & 98\% (462) \\
Char23-D & 85\% (271) & 99\% (183) & 99\% (464) \\
Char45-D\textsubscript{own} & 0\% (326) & 17\% (59) & 95\% (455) \\
Our Eastern training text (25,241 sentences) & 1\% (5437) & 55\% (2026) & 94\% (5970) \\
\bottomrule
\end{tabular}}
\caption{Share of the benchmark's form among competing forms, with the number of counted forms in brackets: \textit{gh'a} `has' (vs.\ \textit{g'ha}, \textit{g'a}, \textit{g'\`a}, \textit{gh'\`a}, \textit{gh'ha}, \textit{g'h\`a}, \textit{l'ha}), \textit{m\`ia} `not' (vs.\ \textit{mia}, \textit{m\'ia}, \textit{miga}, \textit{minga}, \textit{no}, \textit{n\'o}, \textit{non}), \textit{-si\`u} `-tion' (vs.\ \textit{-zi\`u}, \textit{-siun}, \textit{-ziun}, \textit{-zione}, \textit{-sion}, \textit{-zion}, with or without accent). Automatic string counts on the \textit{devtest} outputs; the last row counts our Eastern Lombard training sentences.}
\label{tab:markers}
\end{table}

We take a first, limited look at three features for which the card, written from \textit{dev} in the benchmark's spelling, prescribes one form among several (Table~\ref{tab:markers}).

\textbf{Kimi without help} writes none of the benchmark's \textit{gh'a} (0\%) and 43\% \textit{m\`ia}. Most alternatives are other spellings of the same word (\textit{g'ha}, \textit{gh'\`a}; \textit{mia}), while \textit{l'ha} (77) is an Italian-like form. 
Western-type forms are a minority: \textit{minga} occurs once, but 63 endings are in \textit{-zion} or \textit{-sion} (\textit{nazion}, \textit{situazion}), against 341 \textit{-si\`u}. When translating from Italian, Kimi's issues are thus mostly spelling and Italian-like forms, with some Western-type endings; \citet{signoroni-rychly-2026-fiur} found a stronger Western drift when translating from English.

\textbf{With the card} Kimi follows the requested forms almost always (94\% \textit{gh'a}, 98\% \textit{m\`ia}, 96\% \textit{-si\`u}), and the \textit{-zion}/\textit{-sion} endings drop from 63 to 1. The \textbf{examples from \textit{dev}} steer the output too: fragments alone give 92\% \textit{gh'a}.

\textbf{Students follow the teacher's forms} (ByT5-D 89\%, Char23-D 85\% \textit{gh'a}; both 98--99\% \textit{m\`ia}), \textbf{even against their own training text}: our 25,241 real Eastern sentences write \textit{g'ha} 4,507 times and \textit{gh'a} 32 times. The students also train on these sentences, but their spelling follows the 200k Kimi translations. \textbf{The student without any LLM} (Char45-D\textsubscript{own}) follows the real text and the gold data instead: \textit{g'ha} 322 times, never \textit{gh'a}, and mostly \textit{no} for `not' (37; \textit{m\`ia} 10).

For these three features, then, the forms a system writes follow what describes the variety to it: the card, the examples, or the training text. Here the card mostly moves the \emph{spelling} towards the benchmark's conventions and removes Italian-like and Western-type forms, so part of its chrF++ gain over zero-shot (+9.4--12.4) may be convention matching rather than better Lombard. The human evaluation contains no output without the card, so it does not test this directly; but the annotators, told that consistent spelling variants are not errors, still rank the systems as chrF++ does.

\section{Conclusion}

We built PacìMT, the first Italian$\to$Eastern Lombard translation models, from few, readily available data from dictionaries, sayings, and a Gospel translation. Our own back-translation gives most of the gain from authentic text, LLM translations guided by a one-page grammar card add the rest. By optimizing its architecture, we find that a 23M-parameter student beats both a fine-tuned NLLB 27 times its size and the LLM setup behind its synthetic data. For three features, the spelling of the students follows the description given to the LLM, which suggests that speakers could choose their own variety and spelling when distilling models.

\section*{Limitations}

We train every model once, so small differences between systems may be within run-to-run variation. The card and the prompt examples come from \textit{dev}, and \textit{dev} and \textit{devtest} share their translators and spelling, so our scores measure closeness to one written form; we chose Kimi as the teacher by its \textit{devtest} score, while all other choices use \textit{dev}. We use one benchmark, of formal prose translated from Italian, which could inflate the Lombard$\to$Italian scores.
The pretraining languages selection lacks some linguistically-relevant neighboring varieties, such as Emilian and Romansh (which we encountered in the data), or Piedmontese, which we do not include. While this could be explored in future work, looking at our experiments, we think that the downstream impact would be limited.

The human evaluation covers 100 sentences and two annotators. The analysis of Section~\ref{sec:which} counts three features chosen from the card, in the output of one LLM and its students, and whether a form is a spelling or a variety difference was judged by one of the authors. Finally, the energy figure for the LLM is an estimate based on another, smaller model.

\section*{Ethical Considerations}

Our systems write one spelling of one Eastern Lombard variety. This follows the benchmark and is not a recommendation to speakers. %
Since, in our limited analysis, the forms the systems write follow the card and the examples given to the LLM (Section~\ref{sec:which}), a community could try writing a card for its own variety and spelling and repeating our steps.

We see our models as a starting point for communities that want such tools, not as a replacement for speakers. The two annotators took part as unpaid volunteers.
Training took about 250 GPU-hours, at most 75\,kWh and 30\,kg CO$_2$e (Appendix~\ref{app:energy}). Translating with the 23M model in one greedy pass uses about 1.1\,J per sentence, against an estimated 35--167\,J for a 671B-parameter LLM.

\section*{Use of AI Tools}

We used an AI coding assistant (Claude) throughout the project for code, prompt and text drafts, and literature search. All were subsequently checked, with decisions taken by the authors and logged. All remaining errors are ours. As part of the study, Kimi K3.1 Pro created the synthetic data, and Kimi and Gemma 4 served as judges.

\section*{Acknowledgments}
We would like to thank the annotators for their precious work. We wish also to acknowledge Samuel Frontull for the suggestion to use synthetic data, and Lukas Edman for the idea to test character and byte-level models. This work was supported by the Ministry of Education, Youth and Sports of the Czech Republic through Projects No. LM2023062 LINDAT/CLARIAH-CZ and e-INFRA CZ (ID:90254).

\bibliography{references_v3}
\appendix

\section{Data Cleaning}
\label{app:cleaning}

We filter the monolingual text with a naive Bayes classifier over character 1--4-grams, with eight classes: Eastern and Western Lombard, Italian, Venetian, Ligurian, Friulian, Ladin, and Romansh. A line is rejected only if its best class is not Lombard and beats the best Lombard class by more than 0.15 in average log-probability per n-gram, so that borderline Lombard lines are kept. On a held-out 10\% of each class, the classifier is 94.4\% accurate for Eastern and 96.7\% for Western Lombard, which lose 1.0\% and 1.2\% of their lines. For Romansh it is 96.9\% accurate and rejects 98.5\% of the lines; for Italian, 85.2\% and 87.4\%; for each of the four neighboring languages, between 93.8\% and 96.0\% accurate, rejecting between 94.8\% and 98.2\% of the lines.

\section{Training Settings}
\label{app:hparams}

\paragraph{Pretraining.} One pass over 490,860 lines: 24,543 Eastern Lombard sentences eight times (2,000 more are held out), 98,172 Western Lombard, and 84,119 Venetian, 52,480 Ligurian, 33,683 Ladin, and 26,062 Friulian lines. ByT5 and NLLB train all weights on sentences with 10\% of the words removed and the rest shuffled: locally (window 3) for NLLB, across the whole sentence for ByT5, with learning rate $2\times10^{-5}$ and batch 16; NLLB has no Ladin tag, so we use the Friulian one. The character and subword models reconstruct sentences with 25\% and 30\% of masked spans, with learning rates $3\times10^{-4}$ and $5\times10^{-4}$.

\paragraph{Fine-tuning.} ByT5 and NLLB are fine-tuned with LoRA (rank 16, scaling 32, dropout 0.05, attention and feed-forward layers), with learning rates $3\times10^{-4}$ and $3\times10^{-5}$, batch 16, and at most five epochs for ByT5 (three in distillation) and two for NLLB. The 23M character model has 6 encoder and 3 decoder layers, model size 512, feed-forward size 1,024, dropout 0.1, word dropout 0.05, label smoothing 0.1, and learning rate $7.6\times10^{-4}$; the 15M model has 4 and 2 layers, dropout 0.25, no word dropout, label smoothing 0.2, and learning rate $9.6\times10^{-4}$; the 45M model has 6 and 6 layers with feed-forward size 2,048 and learning rate $4\times10^{-4}$. The subword model uses learning rate $3\times10^{-4}$, dropout 0.15 and label smoothing 0.1. The models trained from scratch use batch 64, at most 30 epochs, and stop after 10 evaluations without improvement.

\paragraph{Distillation data.} The Italian--Lombard gold pairs with at least six Italian words are repeated four times. Synthetic Lombard sentences that share 8 consecutive words with FLORES+ are removed. All models translate with beam search (5 beams).

\section{Energy}
\label{app:energy}
\begin{table}[h]
\centering\small
\adjustbox{max width=\linewidth}{\begin{tabular}{lrrr}
\toprule
 & \textbf{chrF++} & \textbf{J/sent.} & \textbf{J/sent., beam 5} \\
\midrule
Char23-D & 58.0 & 1.1 & 13.1 \\
NLLB-D & 54.3 & 2.1 & 27.0 \\
ByT5-D & 59.8 & 10.7 & 46.4 \\
\midrule
671B LLM, writing only & -- & 35--167 & -- \\
\bottomrule
\end{tabular}}
\caption{GPU energy per \textit{devtest} sentence. Our models: measured on one A40, with power sampled every 0.1\,s, in one pass (greedy decoding, 16-bit, batch 256) and with the settings used for the results (beam 5, 32-bit, batch 64; ByT5: 32). The LLM row is an estimate (see below).}
\label{tab:energy}
\end{table}

\paragraph{Inference.} We measure our models on the GPU board only (Table~\ref{tab:energy}). In one pass, the 23M model loses little (58.0 vs.\ 58.4 chrF++ with beam 5) for about a twelfth of the energy. For the LLM we have no measurement: we use the public data of the ML.ENERGY project \citep{mlenergy2026} for DeepSeek V3.1 (671B parameters, 37B active) on 8 B200 GPUs, 0.61--2.92\,J per output token between 3,072 and 64 parallel requests, times 57 output tokens, our mean per sentence (Qwen tokenizer). This is 30--150 times the 23M model in one pass. It is probably low for Kimi, which has 2.8T parameters (104B active) and reads about 2,600 prompt tokens per sentence, which we do not count; it is also uncertain, since hardware and serving setup differ, and both sides count the GPU only, without cooling or host.

\paragraph{Training.} Training took about 250 GPU-hours, including controls, the size search, the scaling runs, other starting points, and five runs that were interrupted and restarted. At the 300\,W board limit this is at most 75\,kWh, or 30\,kg CO$_2$e at 401\,g/kWh, the carbon intensity of Czechia in 2025 \citep{owid_carbon}. We do not count back-translation, testing, the English translations, local LLM prompting, or earlier abandoned experiments. With the same estimate, Kimi's 226,543 synthetic translations took 2--11\,kWh to write. Training the 23M model alone (2.5 hours) plus Kimi's data pays off after about 250--310 thousand translated sentences, compared with translating them with the LLM; our whole training budget plus Kimi's data after about 1.9--8.3 million.

\section{Additional Results}
\begin{table}[t]
\centering\small
\adjustbox{max width=\linewidth}{\begin{tabular}{lrrrr}
\toprule
\textbf{Model} & \textbf{Params} & \textbf{Size (MB)} & \textbf{Sent./s} & \textbf{chrF++} \\
\midrule
Char15-D & 15M & 62 & 0.52 & 56.4 \\
Char23-D & 23M & 91 & 0.50 & 58.4 \\
Char45-D & 45M & 179 & 0.17 & 58.6 \\
ByT5-D & 582M & 2,327 & 0.11 & 60.2 \\
NLLB-D & 615M & 2,460 & 0.35 & 55.5 \\
\bottomrule
\end{tabular}}
\caption{Models distilled from Kimi: parameters, size in 32-bit precision, approximate CPU speed (8 threads, beam 5, batch 16, on a shared server), and chrF++ on \textit{devtest}.}
\label{tab:footprint}
\end{table}
\begin{table}[t]
\centering\small
\begin{tabular}{lcc}
\toprule
\textbf{Model} & \textbf{chrF++} & \textbf{BLEU} \\
\midrule
ByT5-D & 60.2 & 31.9 \\
ByT5-BT$\to$D & 60.5$^*$ & 32.4$^*$ \\
\midrule
NLLB-D & 55.5 & 26.5 \\
NLLB-BT$\to$D & 55.9$^*$ & 26.8 \\
\midrule
Char45-D & 58.6 & 26.2 \\
Char45-D+pt & 58.3 & 27.4 \\
\midrule
Char23-D & 58.4 & 29.5 \\
Char23-D+pt & 57.8$^*$ & 27.9$^*$ \\
\midrule
Char45-D\textsubscript{own} & 52.0 & 21.8 \\
Char45-D\textsubscript{own}+pt & 51.7$^*$ & 21.8 \\
\bottomrule
\end{tabular}

\caption{Distilled models that differ only in where training starts (+pt: from our pretraining instead of random weights; BT$\to$D: continued from the back-translation model). Italian$\to$Eastern Lombard on \textit{devtest}. $^*$Different from the row above, $p<0.05$ (paired approximate randomization, 10,000 samples).}
\label{tab:start_point}
\end{table}
\begin{table*}[t]
\centering\small
\adjustbox{max width=\linewidth}{\begin{tabular}{lccccccc}
\toprule
\textbf{Model} & \textbf{zero-shot} & \textbf{similar sentences} & \textbf{fragments} & \textbf{fragments (Lombard)} & \textbf{card} & \textbf{card + sentences} & \textbf{card + fragments} \\
\midrule
Kimi K3.1 Pro & 47.0 & 58.7 & 63.7 & 63.5 & 56.4 & 62.1 & \textbf{65.0} \\
Gemma 4 31B & 36.0 & 49.7 & 56.4 & 55.9 & 48.4 & 55.4 & \textbf{58.8} \\
Mistral Medium 3.5 & 34.2 & 49.8 & 55.6 & 54.7 & 46.3 & 54.6 & \textbf{57.9} \\
Qwen3.5 27B & 33.5 & 49.0 & 55.4 & 55.0 & 45.6 & 53.0 & \textbf{57.6} \\
EuroLLM 22B & 29.1 & 37.7 & 38.4 & 37.2 & 30.3 & 38.6 & \textbf{41.2} \\
LLaMAntino-3 8B & 28.5 & 37.1 & 38.7 & 37.0 & 31.9 & 40.0 & \textbf{40.6} \\
Qwen3.5 2B & 28.2 & 33.4 & 35.1 & 33.0 & 29.4 & 33.3 & \textbf{36.5} \\
TowerInstruct 7B & 27.2 & 29.1 & 25.6 & 16.1 & 28.8 & \textbf{29.4} & 23.7 \\
\bottomrule
\end{tabular}}
\caption{chrF++ of every LLM with every prompting strategy (Italian$\to$Eastern Lombard, \textit{devtest}, temperature 0, examples retrieved from \textit{dev}). Bold: best strategy per model. Similar sentences: three examples retrieved with BM25; (Lombard): instructions written in Lombard.}
\label{tab:prompting_full}
\end{table*}
\begin{table}[t]
\centering\small
\adjustbox{max width=\linewidth}{\begin{tabular}{lcc}
\toprule
\textbf{Training data} & \textbf{ByT5} & \textbf{NLLB} \\
\midrule
\multicolumn{3}{l}{\textit{Emilian sentences removed}} \\
Own back-translation & 52.3 / 21.9 / 0.644 & 47.2 / 17.4 / 0.637 \\
Kimi back-translation & 53.8 / 24.0 / 0.645 & 47.8 / 17.9 / 0.638 \\
\midrule
\multicolumn{3}{l}{\textit{Emilian sentences kept}} \\
Own back-translation & 51.8 / 21.4 / 0.648 & 46.8 / 17.0 / 0.635 \\
Own back-translation, two rounds & 52.8 / 22.1 / 0.654 & 47.7 / 17.9 / 0.638 \\
Kimi back-translation & 54.5 / 24.9 / 0.647 & 48.7 / 19.0 / 0.638 \\
\bottomrule
\end{tabular}}

\caption{Back-translation runs with and without the 1,302 Emilian sentences (Italian$\to$Eastern Lombard, \textit{devtest}, chrF++ / BLEU / COMET).}
\label{tab:emilian}
\end{table}
\begin{table}[t]
\centering\small
\begin{tabular}{lccccc}
\toprule
\textbf{Forward pairs} & 0 & 25k & 50k & 100k & 200k \\
\midrule
ByT5 (582M) & 54.7 & 58.7 & 59.7 & 59.8 & 60.2 \\
Character (23M) & 17.8 & 58.0 & 58.3 & 57.9 & 58.4 \\
Subword (51M) & 45.7 & 56.0 & 56.4 & 56.4 & 56.9 \\
NLLB (615M) & 48.8 & 54.4 & 54.8 & 56.1 & 55.5 \\
\bottomrule
\end{tabular}

\caption{chrF++ on \textit{devtest} by the number of Kimi translations into Lombard (Figure~\ref{fig:scaling}); all models also train on the gold data and Kimi's back-translations.}
\label{tab:scaling}
\end{table}
\begin{table*}[t]
\centering\small
\adjustbox{max width=\linewidth}{\begin{tabular}{lcccc}
\toprule
\textbf{Model} & \textbf{Italian$\to$Lombard} & \textbf{Lombard$\to$Italian} & \textbf{English$\to$Lombard} & \textbf{Lombard$\to$English} \\
\midrule
ByT5, gold data & 31.6 / 5.2 & 56.9 / 31.3 & 16.4 / 1.1 & 31.9 / 8.1 \\
ByT5, + own back-translation & 52.3 / 21.9 & 61.4 / 33.8 & 21.3 / 2.9 & 31.7 / 5.7 \\
ByT5, distilled from Kimi & 60.2 / 31.9 & 75.6 / 57.8 & 37.1 / 11.2 & 46.7 / 18.6 \\
NLLB, gold data & 38.3 / 10.5 & 64.9 / 43.0 & 27.8 / 5.2 & 45.8 / 17.6 \\
NLLB, + own back-translation & 47.2 / 17.4 & 66.8 / 45.3 & 31.8 / 6.9 & 46.0 / 17.2 \\
NLLB, distilled from Kimi & 55.5 / 26.5 & 72.9 / 54.3 & 37.7 / 11.2 & 50.0 / 22.2 \\
Subword, distilled from Kimi & 56.9 / 27.5 & 69.1 / 45.9 & 33.8 / 8.4 & 40.7 / 12.2 \\
Character 23M, distilled from Kimi & 58.4 / 29.5 & 70.7 / 48.6 & 32.6 / 7.5 & 39.7 / 11.4 \\
Character 45M, distilled from our ByT5 & 52.0 / 21.8 & 66.8 / 43.1 & 31.2 / 6.4 & 40.9 / 11.7 \\
\bottomrule
\end{tabular}}

\caption{All four translation directions on \textit{devtest} (chrF++ / BLEU).}
\label{tab:directions}
\end{table*}

\section{Prompt Templates}
\label{app:prompts}
We reproduce the templates verbatim; square brackets mark the parts filled in for each sentence. We decode with temperature 0. All strategies with English instructions share this system prompt:
\begin{Verbatim}[breaklines,breakanywhere=false,fontsize=\scriptsize,frame=single,framesep=2mm]
You are a professional translator translating from Italian to Eastern Lombard.
\end{Verbatim}

\subsection{Zero-shot}
\begin{Verbatim}[breaklines,breakanywhere=false,fontsize=\scriptsize,frame=single,framesep=2mm]
Translate the following text from Italian to Eastern Lombard:

[source sentence]

Provide the translation enclosed strictly within <translation>...</translation> tags.
\end{Verbatim}

\subsection{Similar sentences}
We retrieve three example pairs with BM25 \citep{robertson2009bm25}.
\begin{Verbatim}[breaklines,breakanywhere=false,fontsize=\scriptsize,frame=single,framesep=2mm]
Translate the following text from Italian to Eastern Lombard. Here are some example translations:

Italian: [Italian example 1]
Eastern Lombard: [Eastern Lombard example 1]

Italian: [Italian example 2]
Eastern Lombard: [Eastern Lombard example 2]

Italian: [Italian example 3]
Eastern Lombard: [Eastern Lombard example 3]

Now translate:
Italian: [source sentence]
Eastern Lombard:

Provide the translation enclosed strictly within <translation>...</translation> tags.
\end{Verbatim}

\subsection{Fragments}
\label{app:fragments}
Fragments of one to seven words are retrieved as in \citet{frontull2025compensating}, with at most six fragments per sentence and three examples per fragment; the template shows two fragments with one example each.
\begin{Verbatim}[breaklines,breakanywhere=false,fontsize=\scriptsize,frame=single,framesep=2mm]
Translate the following sentence from Italian into Eastern Lombard:

"[source sentence]"

Here are validated examples illustrating the translation of key fragments of this sentence:

Examples illustrating the usage of "[fragment 1]":
  - Italian: [Italian sentence containing fragment 1]
    Eastern Lombard: [its Eastern Lombard translation]

Examples illustrating the usage of "[fragment 2]":
  - Italian: [Italian sentence containing fragment 2]
    Eastern Lombard: [its Eastern Lombard translation]

Now provide ONLY the final translation into Eastern Lombard:

Provide the translation enclosed strictly within <translation>...</translation> tags.
\end{Verbatim}

\subsection{Fragments with Lombard instructions}
System prompt:
\begin{Verbatim}[breaklines,breakanywhere=false,fontsize=\scriptsize,frame=single,framesep=2mm]
Té ta sét ün tradutùr profesiunista che el vólta dal italiàn al lombàrt orientàl.
\end{Verbatim}
User prompt:
\begin{Verbatim}[breaklines,breakanywhere=false,fontsize=\scriptsize,frame=single,framesep=2mm]
Vólta chèla fras ché dal italiàn al lombàrt orientàl:

"[source sentence]"

Ché sóta gh'è di ezèmpe verifegàcc che i fà vedè cóme voltà di tòch importàncc de chèsta fras:

Ezèmpe per el tòch "[fragment 1]":
  - Italiàn: [Italian sentence containing fragment 1]
    Lombàrd orientàl: [its Eastern Lombard translation]

Ezèmpe per el tòch "[fragment 2]":
  - Italiàn: [Italian sentence containing fragment 2]
    Lombàrd orientàl: [its Eastern Lombard translation]

Adès mèt zó SULAMÈNT la tradusiù finàl in lombàrt orientàl (sènsa ótre spiegasiù o comèncc):

Mèt la tradusiù tra <translation> e </translation>.
\end{Verbatim}

\subsection{Grammar card strategies}
\label{app:card}
The strategies with the card keep the user prompt of the same strategy without it; the system prompt becomes the shared one, followed by the card and by this line:
\begin{Verbatim}[breaklines,breakanywhere=false,fontsize=\scriptsize,frame=single,framesep=2mm]
Follow these conventions when translating into Eastern Lombard.
\end{Verbatim}
The card:
\begin{Verbatim}[breaklines,breakanywhere=false,fontsize=\scriptsize,frame=single,framesep=2mm]
# EASTERN LOMBARD — FLORES WRITING CONVENTIONS (east_flores_conventions_v1)

## Task
Translate from Italian into Eastern Lombard (Bergamo/Brescia area), written the way the reference translations are written.
The rules below describe how those texts are actually written. They are not a normative standard, and some are tendencies rather than absolute rules.
Translate the meaning naturally; do not gloss the Italian word for word.

## 1. Articles
- Masculine singular: `el` at the start of a sentence or after a consonant; `'l` after a vowel, and usually also before a vowel: el Sul, che 'l è, 'l intervènt, de 'l Ovechkin.
- Feminine singular: `la`; `l'` before a vowel: la pulisìa, l'Austràlia.
- Plural: `i` (masculine), `le` (feminine): i manifestàncc, le autorità.
- Person names take the article: El Nadàl, el Hsieh, 'l Ma.
- Indefinite: `en` / `'n` (masculine), `'na` (feminine): en chip, 'n nöf strümènt, 'na pìsta. Do not use ün / üna.

## 2. Prepositions with articles
- de: de 'l, de la, d'i (masc. pl.), dèle (fem. pl.); before a vowel often del': del'Uniersità.
- a: a 'l, a la, a i, a le.
- da: da 'l, da la, da i.
- sö: söl, söla, söi, söle.
- con: col, co' la, co' 'n, con.
- in: 'n (also en): 'n Kenya, 'n de 'l, 'n de la, 'n d'i, 'n dèle. At the start of a sentence: 'N de la …
- Elide the initial i-/in-/im- of a word after a vowel: 'ncö, 'nda, 'ntùren, 'nfìna, 'nsèma, 'mportànt, 'nterumpìt.

## 3. Subject clitics
- Required before the finite verb even when the subject is stated: El JAS 39C 'l è borlàt zó; la pulisìa la gh'a domandàt; i docümèncc i gh'a dimostràt; le autorità le gh'a mìa dichiaràt.
- 2nd person singular: ta.
- With è / éra, the plural clitic is `i` for both genders, even with a feminine subject: i è, i éra, le cèlule i è. With other verbs the feminine plural clitic is le: le gh'a, le s'è.
- After che: che 'l, che la, che i.

## 4. "Be", "have", reflexive
- Be, present: 'l è (masculine and impersonal), l'è (usually feminine), i è (plural).
  'l è nesesàre, 'l è posìbol, la protèsta l'è scuminciàda, i è stacc.
- Be, imperfect: 'l éra, l'éra, i éra. Infinitive: éser.
- Have and the auxiliary "have": gh'a in all third persons: 'l gh'a dit, la gh'a it, i gh'a anunciàt, le gh'a cuntribuìt.
  Imperfect and pluperfect auxiliary: gh'éra ('l gh'éra firmàt). Conditional: gh'arès. Infinitive: ìga.
- c'è = gh'è, c'era = gh'éra.
- Reflexive and impersonal clitic: sa (s' before a vowel): 'l sa riferés, sa tratàa, le sa verìfica, 'l s'è ribaltàt, i s'è dimitìcc.
  With an infinitive, -ssa is attached: spostàssa, troàssa, mantignìssa.
- se means "if": ach se, se sa dòpra.

## 5. Negation
- mìa after the finite verb or auxiliary: i è mìa trasferìbii, 'l gh'a mìa 'na crösta, sa esclüde mìa.
- mìa before an infinitive: per mìa pagà.
- Never use the Italian non.

## 6. Verbs
- Italian passato remoto → most often the pluperfect with éra / gh'éra (furono evacuati → i éra stacc evacuàcc, iniziarono → i gh'éra scuminciàt), otherwise the compound past (fu → 'l è stat). Never a synthetic past.
- Imperfect: -àa, -ìa: sa tratàa, la controlàa, le sa troàa.
- Future: -arà / -erà: 'l sarà, i ponterà, la deenterà.
- Conditional: -arès / -erès: 'l sarès, 'l pöderès, i sarès.
- Subjunctive: sàbes (sia), födès (fosse), -ìes / -àes: püdìes.
- Progressive: ré a + infinitive: l'éra ré a 'nda.
- Italian gerund: col + infinitive (col doprà, col dì) or 'n de 'l + infinitive.
- Past participles: -àt / -àda / -àcc / -àde; -ìt / -ìda / -ìcc / -ìde: stat, stàda, stacc, stàde; cunusìt.
- 2nd person plural: -ìf / -ìef: cunusìf, sarìef.

## 7. Spelling
- Mark the stressed vowel with a grave or acute accent in most words of more than one syllable: giornàda, Medizìna, sensiàcc, Paés, persùne, diresiù.
- One-syllable words: usually unaccented when they end in a consonant (stat, fat, dit, gat), accented when stressed and ending in a vowel (è, sö, zó, fò, piö, pò, dù, sò).
- Front rounded vowels: ö, ü (piö, töcc, lü, sübit).
- Italian -zione → -siù: dimustrasiù, elesiù, diresiù.
- Final /tʃ/ → -cc: sensiàcc, töcc, póncc, facc.
- Final /k/ → -ch in most words: tràfich, diagnòstich, ètnich. A few short common words are usually written with -c: poc, föc.
- /stʃ/ → s-c: s-citì (children), chès-ce, pos-cc.
- Voiced s → z: rizültàt, crìzi, bàze.
- Single consonants. Write ss only in reflexive infinitives (spostàssa) and in unadapted names and loans.

## 8. Names, numbers, punctuation
- Keep names, numbers, units, codes and quotation marks as in the source.
\end{Verbatim}

\subsection{Prompts used to generate the synthetic data}
\label{app:synthprompts}
To create the synthetic data, Italian$\to$Lombard uses card + fragments, with fragments retrieved from the gold training data; Lombard$\to$Italian uses the zero-shot prompt with the two languages swapped.

\subsection{LLM judge}
\label{app:judge}
System prompt:
\begin{Verbatim}[breaklines,breakanywhere=false,fontsize=\scriptsize,frame=single,framesep=2mm]
You are a careful native-speaker evaluator of translations from Italian into Eastern Lombard (the Lombard varieties of Bergamo and Brescia). You follow the Error Span Annotation protocol.

You get an Italian source sentence and ONE candidate translation. Judge the translation against the source only.

1. Mark every error span in the translation (copy the exact wrong words from the translation):
   - "minor": style, a small grammar slip, awkward or less natural wording; the meaning is kept.
   - "major": the meaning is changed or lost, a wrong word, an Italian word left untranslated, nonsense, a
     serious grammar error.
   Spelling variants that follow a consistent written convention are NOT errors. Italian words or forms,
   Western Lombard or other dialects where an Eastern Lombard form exists ARE errors (minor or major depending
   on how much they hurt understanding). A translation that differs from how you would translate is not wrong
   if it is correct.
2. Say whether content of the Italian is missing from the translation: "none", "minor" or "major".
3. Give an overall score from 0 to 100: 0 = no meaning kept; 33 = some meaning kept, hard to follow;
   66 = most meaning kept, few errors; 100 = perfect meaning and grammar. Any value in between is allowed.

Answer with ONLY this JSON object, nothing else:
{"errors": [{"text": "<exact words from the translation>", "severity": "minor" | "major"}], "omission": "none" | "minor" | "major", "score": <integer 0-100>}
\end{Verbatim}
User prompt:
\begin{Verbatim}[breaklines,breakanywhere=false,fontsize=\scriptsize,frame=single,framesep=2mm]
Italian source:
[source sentence]

Eastern Lombard translation:
[translation]
\end{Verbatim}

\section{Annotation Instructions}
\label{app:annotation}

The annotators used the Italian version of the annotation page; we reproduce its English version below. Each item shows the Italian source and one translation, without reference or system name.
You will judge translations from \textbf{Italian} into \textbf{Eastern Lombard}. Each Italian sentence comes with several translations, shown one after another. Judge each on its own: several can be good. There are 698 translations in all, about 6.9 hours of work; you can stop and continue whenever you like.

\paragraph{1. Mark the errors}
\begin{itemize}
\item \textbf{Minor} (tap once): style, a small grammar slip, awkward or less natural wording. The meaning is kept.
\item \textbf{Major} (tap twice): the meaning is changed or lost, a wrong word, an Italian word left untranslated, nonsense, a serious grammar error.
\item Tap a third time to clear. Mark every word of a wrong phrase. If something in the Italian is \textbf{missing}, say so below the translation.
\end{itemize}

\paragraph{2. Give an overall score with the slider}

Left end = no meaning kept; a third = some meaning kept, hard to follow; two thirds = most meaning kept, few errors; right end = perfect meaning and grammar. No number is shown, on purpose. You must move the slider on every item.

\paragraph{What counts as an error}

Spelling variants that follow a consistent written convention are \textbf{not} errors, and neither is a correct translation that differs from how you would translate. Italian words or forms, or Western Lombard or other dialects where an Eastern form exists, \textbf{are} errors (minor or major depending on how much they hurt understanding).

\paragraph{Saving and sending}

Your work is saved in this browser on this device as you go. Do not clear the browser data. When you finish (and now and then as a backup), use \textbf{Send results} in the menu and send the file to whoever sent you this page.

You do not see a reference translation and you do not know where each translation comes from.
\end{document}